\documentclass{article}
\usepackage{spconf,amsmath,graphicx,hyperref,xcolor,booktabs}
\makeatletter
\def\title#1{\gdef\@title{#1}}
\makeatother
\usepackage{amssymb}
\usepackage[svgnames]{xcolor}
\usepackage[inkscapelatex=false]{svg}
\hypersetup{colorlinks=true, urlcolor=blue, linkcolor=black, citecolor=black}

\title{EvSpeech: Learning to Reconstruct Speech with an Event Camera}

\name{\upshape\begin{tabular}{@{}c@{}}
  Yianni Karabatis$^{*}$, Levi Burner, Eadom Dessalene, Matthew Nolan, \\
  Christopher A. Metzler, Cornelia Ferm\"uller, Ramani Duraiswami$^{\dagger}$, Yiannis Aloimonos$^{\dagger}$
  \end{tabular}%
  \thanks{$^{*}$Corresponding author. $^{\dagger}$Equal advising. Levi Burner gratefully acknowledges the support of the TRX Systems Postdoctoral Fellowship.}}

\address{University of Maryland, College Park \\
  \small\texttt{\{yianni, lburner, edessale, mttnln, metzler, fermulcm, ramanid, jyaloimo\}@umd.edu} \\
  \small\url{https://ykarabatis.github.io/evspeech/}}

\usepackage{graphicx}
\usepackage{caption} 

\makeatletter
\let\old@maketitle\@maketitle
\renewcommand{\@maketitle}{%
  \old@maketitle
  \vspace{-1em}
  \centering
  \includegraphics[width=\textwidth]{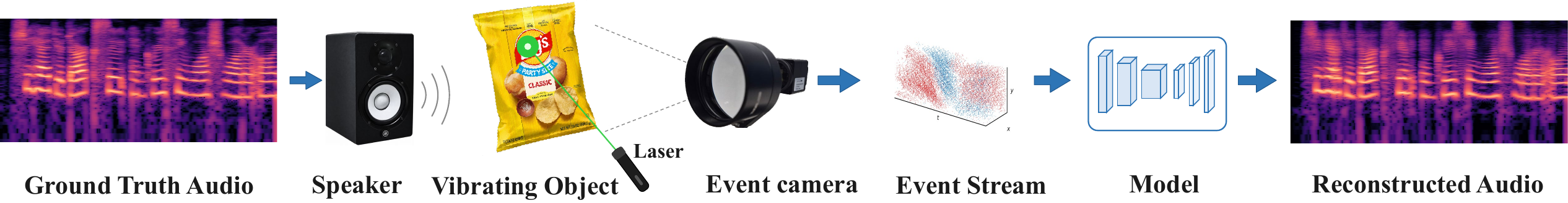}
  \captionof{figure}{\textbf{Pipeline:} Audio displaces a chip bag which is observed by an event camera from which our method reconstructs speech. }
  \label{fig:pipeline}
  \vspace{1.5em}
}
\makeatother

\begin{document}

%
\maketitle

\begin{abstract}
This work introduces the first event-based visual microphone method trained on real-world data.
Specifically, an event camera observes defocused laser speckle reflected from a chip bag placed near a loudspeaker, and a network maps the event stream to a log-mel spectrogram.
Prior work relies on hand-derived models or simulation-based training, which cannot capture the idiosyncratic responses of real-world objects to sound. We overcome this challenge by training on microsecond-synchronized events and audio. Compared to prior work, our method's performance significantly exceeds SOTA methods qualitatively and quantitatively. This is because training accounts for an object's real-world frequency response, allowing the network to learn priors useful at inference. Audio samples are available online.
Our results demonstrate a clear advantage to using experimental data in the visual microphone problem.

\end{abstract}
\section{Introduction}
\label{sec:intro}
\begin{figure}[t]
\centering%
\includegraphics[width=\linewidth]{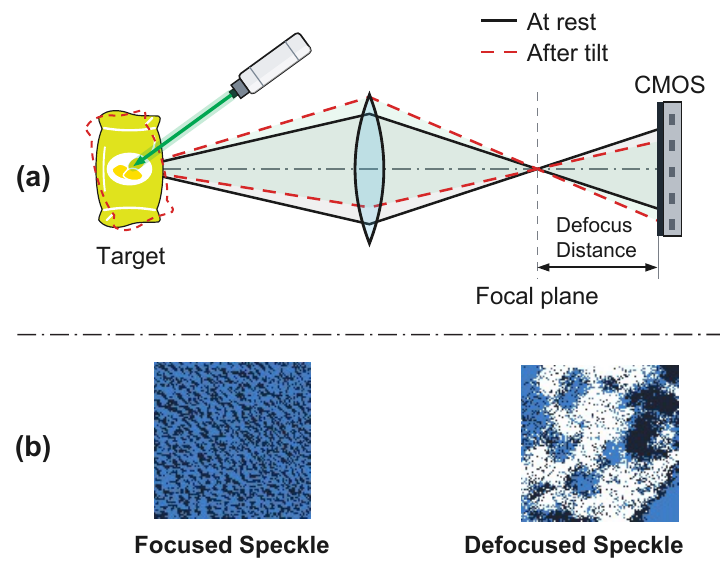}
\caption{\textbf{Defocused Speckle Overview.} \textbf{(a)} The chip bag is displaced by the sound source and laser speckle is reflected to the sensor. \textbf{(b)} When the sensor is placed at the focal plane \textit{(left)}, speckle displacement is limited and noisy. When the sensor is placed at a defocused distance \textit{(right)}, a healthy speckle pattern appears and the displacement is more apparent.}
\label{fig:defocus}
\end{figure}

Sound is a change in air pressure caused by a vibrating source. This change travels as a wave and when it reaches an object, applies force.
The object's mechanical response to these small, high-frequency forces causes minute displacements of its surface.
If this displacement can be measured, the sound can be recovered visually \cite{zalevsky2009simultaneous,freeman}.
However, at reasonable distances, the real-world object's displacement is sub-pixel \cite{freeman}, limiting performance. Defocused laser speckle can overcome this issue \cite{sheinindual, Kichler:2025, bagon:2026:hearingShape, shirakawa2025event, event2audio, yin2025evmic} by amplifying the displacements of real-world objects into vibrations spanning dozens of pixels (Figure~\ref{fig:defocus}) \cite{gregory1976basic, tiziani1972study}.
Notably, no existing work uses recorded data to account for the real-world acoustic response of objects. Instead, either classical methods are used directly \cite{sheinindual, Kichler:2025, bagon:2026:hearingShape, event2audio, cvprworkshop} or are trained in simulation \cite{yin2025evmic}.



For speech reconstruction, an object's acoustic response must be measured up to approximately 8 kHz. This is challenging with traditional frame-based cameras. Prior work either captures high-speed video at 2,200-22,000 fps \cite{freeman, bagon:2026:hearingShape} or capitalizes on known timing differences between scanlines of a rolling shutter camera \cite{sheinindual}. Event cameras have been shown to be a promising alternative, requiring less light and communication bandwidth \cite{zhou2025event, event2audio, yin2025evmic}.
They accomplish this by capturing brightness changes with microsecond-precise timestamps, instead of accumulating photons over an interval.


Last year, several groups demonstrated intelligible speech reconstruction with event cameras by denoising of event-rate \cite{shirakawa2025event}, measuring optical flow \cite{event2audio, optic}, and learning in simulation \cite{yin2025evmic, zhou2025event}. However, these methods cannot account for the complex mechanical response of real-world objects to sound. 
Training on real recordings would capture the real response,
but requires aligning the event camera's and audio source's
clocks with microsecond precision. 
Indeed, even at the low rate of 16 kHz, audio samples are only $62.5\,\mu\mathrm{s}$ apart; even sub-millisecond desynchronization will degrade the ground truth signal used for learning. Further, this synchronization is difficult to estimate a priori, as it is determined by digital and analog delays in the audio hardware and the speed of sound.
Our method overcomes these challenges by pairing real events with reference audio at microsecond precision to train a reconstruction network. 

The contributions of this paper are as follows:
\begin{itemize}
  \item We present the first deep learning-based visual microphone trained on real event streams synchronized with audio at microsecond precision.
  \item We achieve SOTA speech reconstruction from visual vibrations captured on an empty chip bag, highlighting the value of accurately aligned real-world training data.
  \item Upon acceptance, we will release our dataset and code, including the microsecond synchronization scheme.
\end{itemize}

\section{Related Works}
\label{sec:related_works}
\subsection{Frame-based Approaches}
Davis et al. recovered intelligible speech from high-speed video by measuring the subpixel motion of a chip bag's surface \cite{freeman}. They also demonstrated partial audio recovery from a rolling-shutter camera through the timing differences between the scanlines.
The method requires a high frame-rate, short exposures, and thus, substantial illumination.
\subsection{Active Illumination and Speckle Vibrometry}
The early work of \cite{tiziani1972study} measured small surface tilts by tracking shifts in
laser speckle at the Fourier plane. Gregory \cite{gregory1976basic} later examined the physical principles of defocused speckle photography, showing how the optical geometry could separate surface tilt from linear displacement.

Multiple works use rolling-shutter timing to sample speckle motion above the cameras' frame rates \cite{sheinindual, wu2021, Liang2025}. Kichler et al. observe speckle motion at multiple points on a single object to auditorily characterize material and density \cite{Kichler:2025}.  Bagon et al. used the object's vibration modes to combine measurements from multiple surface points and compensate for resonance when recovering audio \cite{bagon:2026:hearingShape}. One work reconstructs audio from a target 300 meters away \cite{Bianchi19}.

\subsection{Event-based Vibration Sensing}
\cite{cvprworkshop,tpami2025} present event-based visual microphones which investigate sound recovery from reflections on deformed surfaces. \cite{shirakawa2025event} recovers audio from a bag of chips using defocused speckle, inferring motion direction from local minima in a denoised speed signal. Cai et al. recover speckle motion through optical flow and demonstrate audio reconstruction from multiple sources and under environmental disturbances, with processing speeds approaching real time \cite{event2audio}. These are classical approaches that do not train an event-to-audio network.

\subsection{Learned Audio Reconstruction and Training Data}
Learning approaches have been used to estimate and magnify small motions. \cite{zhou2025event} uses a beamsplitter to record with an event and RGB camera and generate audio through a motion estimation network trained on simulated data.

EvMic is the first learning-based approach to reconstruct audio from events \cite{yin2025evmic}. They leverage synthetic data to bypass the difficult task of synchronizing a noisy event stream to an audio interface. Their visual displacements are generated by moving objects according to an audio waveform in Blender and are then converted to events with V2E \cite{v2e}.

The methods above recover speech, but noise and distortion, reliance on hand-derived models, and lack of experimental data still limit quality. Our method trains on real recordings, featuring events and audio waveforms synchronized with microsecond precision. By reproducing the setup of \cite{event2audio}, we demonstrate improved audio reconstruction. Further, we evaluate on the TIMIT dataset, which contains fast, connected speech.

\section{Methods}
\label{sec:method}
Below we describe how we set the per-band loss weights, the reconstruction network and its training, and our microsecond-accurate data collection.

\begin{figure}[t]
\centering
\includegraphics[width=\linewidth]{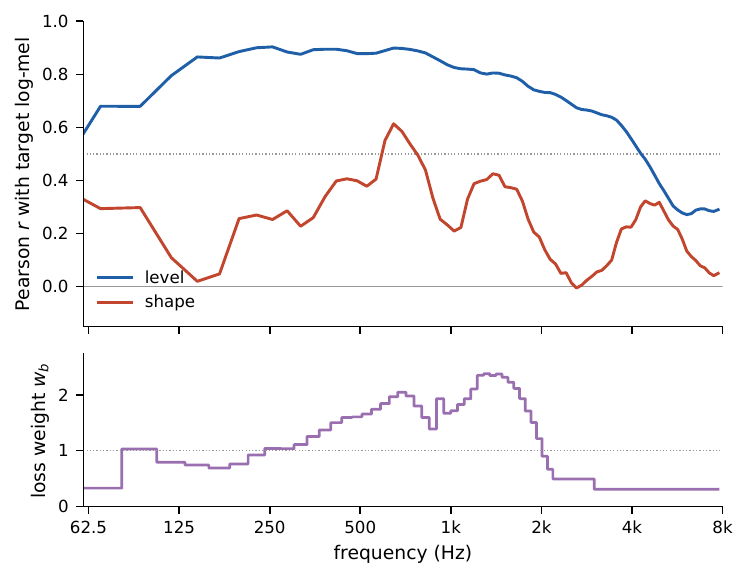}
\caption{\textbf{Per-band weighting.}
\emph{Top:} The real-world object's per-band log-power correlation over time with the target audio, as level and shape; level (blue)
includes loudness, shape (red) removes it. \emph{Bottom:} the final per-band loss weights used in training.}
\label{fig:channel}
\end{figure}

\subsection{Loss Weighting per Frequency Band}
\label{sec:loss_weighting}
The objective is a per-band weighted $L_1$ loss where each band's error is scaled by a weight $w_b$ that is proportional to an estimate of the object's frequency response and a band's importance to speech reconstruction.
We accumulate signed event counts per pixel in $62.5\,\mu\mathrm{s}$ bins
(16\,kHz) and take a 25\,ms STFT every 10\,ms. Writing $X_p$ for the timeseries of STFT's of
pixel $p$'s event count signal and $H_{b,k}$ for the filterbank generating the target's 80-band mel spectrogram,
the event band power is
\begin{equation}
P_b^{E}[j]=\sum_{p\in\mathrm{ROI}}\sum_k H_{b,k}\lvert X_p[j,k]\rvert^2,
\end{equation}
with $j$ indexing 10\,ms frames, $k$ the STFT bands, $b$ the mel bands, and the final summation sums over all pixels. The
target band power $P_b^{A}[j]$ is formed the same way from the ground truth audio's
STFT, without the sum over pixels. For either signal, $q\in\{E,A\}$, band
\emph{level} and spectral \emph{shape} are
\begin{equation}
L_b^q[j] = \log\!\left(P_b^q[j]+\epsilon\right),
\qquad
S_b^q[j] = L_b^q[j]-\tfrac{1}{80}\textstyle\sum_{b'}L_{b'}^q[j].
\end{equation}

We compute the Pearson correlation coefficient for each band's power across time,
$r_b=\operatorname{corr}_j(L_b^{E},L_b^{A})$ and
$r_b^{\mathrm{shape}}=\operatorname{corr}_j(S_b^{E},S_b^{A})$.
Correlation of level with the reference scores high because it naively favors loudness.
However, shape isolates which bands carry spectral information (Figure \ref{fig:channel}). Thus, we use shape exclusively when computing the loss weights.

To produce the final weights, we clip $r_b^{\mathrm{shape}}$ at zero, average symmetrically over five bands, divide by its
maximum, and clip below by $0.15$, so that every band has some weight. Bands above 3\,kHz are capped at 0.15 due to noise, bands below 90 Hz are multiplied by 0.25, and bands from 900 to 3{,}000\,Hz are multiplied by
$1.6$, giving more weight to bands critical for mid-formant structure. The final weights are shown in Figure \ref{fig:channel} and are used in the L1 loss

\begin{equation}
\mathcal{L}=\sum_{b,j}w_b\left\lvert\hat{y}_b[j]-y_b[j]\right\rvert,
\end{equation}
where $y_b[j]$ is the log-mel target, $\hat{y}_b[j]$ the prediction, and $w_b$ the per-band weight.

Training was accomplished in two stages where the second stage used these final weights. The first stage used weights with a floor of $0.3$, did not cap high frequencies, and did not weight bands crucial to mid-formant structure. In summary, this weighting prevents the network from attempting to accurately reconstruct bands not present on the real-world object while encouraging good performance on bands important for phonemes.


\subsection{Network}
\label{sec:model}
The network maps 3\,s of events from the $51\times51$ ROI to an
80-band, 301-frame log-mel spectrogram. Each band is normalized by its
training-split mean and variance. The encoder produces a
spectrogram-like intermediate, with additional features, that assumes precise temporal
synchronization so that an unknown phase-shift does not have to be accounted for.

\textit{Event representation:} events are binned at $62.5\,\mu\mathrm{s}$,
matching the 16\,kHz audio rate (8\,kHz Nyquist), with two channels per voxel:
the signed and the total event count.

\textit{Per-pixel filterbank:} 64 trainable temporal filters are applied to each
pixel's two-channel signal, shared across pixels, with 25\,ms windows and a
10\,ms hop. They are initialized as 32 cosine--sine pairs at mel-spaced
frequencies from 60 to 7{,}600\,Hz, Hann-tapered to reduce spectral leakage.

\textit{Log-squared responses:} each filter response $h$ becomes $\log(h^2+\epsilon)$
before aggregation. Squaring prevents opposite-signed responses to the same
speckle motion from cancelling across pixels; the logarithm compresses dynamic
range.

\textit{Spatial aggregation:} three convolutional blocks combine neighboring
pixel features, which are spatially averaged and concatenated with the mean of
the log-squared responses to give one feature vector per frame.

\textit{Bidirectional attention decoder:} two temporal convolutional blocks and
learned positional embeddings feed four bidirectional transformer layers, then a
convolutional block and a $1\times1$ projection. Because reconstruction is
offline, attention spans the full 3\,s window, supplying phonetic context for
spectral detail the events represent weakly above roughly 2\,kHz.


\subsection{Data Collection}
\label{sec:data}
The camera and audio interface use independent clocks, and sound propagation
adds a delay, so event timestamps and their spectrogram targets are misaligned.
Each sequence is played as one two-channel file from a Universal Audio Apollo
Twin X Duo at 96\,kHz: channel one sends speech to a Yamaha HS5 monitor, channel
two a square wave to the EVK4 external trigger, with voltage verified on an oscilloscope. The
camera timestamps every trigger edge, and those edges are known in audio
samples, so a per-take linear fit maps camera time to audio time, removing
offset and drift ($-2.5$ to $-3.9$\,ppm).
A click preceding each utterance gives the remaining converter, amplifier and
acoustic delay, averaging $2{,}188.6\,\mu\mathrm{s}$ with an
$11\,\mu\mathrm{s}$ spread. Events are thus aligned to the played waveform
within a fraction of a 16\,kHz sample, and because the target is the source file
rather than a microphone recording it carries no room noise. We record all 630
TIMIT speakers, one recording each, on a fixed geometry, totaling 7.6 hours. We
keep TIMIT's speaker split, holding out its 168 TEST speakers and reserving 46
of the 462 TRAIN speakers for validation.

\begin{table}[t]
  \centering
  \caption{Speech reconstruction results (1787 sequences, 168 unseen speakers).
   Vocoder Ceiling results from putting ground truth through vocoder.
   EvMic scores resulted from their setup, which uses a laser matrix and chip-bag.
  }
  \label{tab:main-results}
  \resizebox{\columnwidth}{!}{
  \begin{tabular}{l c c c c c}
    \toprule
    Method & Vocoded & ESTOI $\uparrow$ & STOI $\uparrow$ & PESQ $\uparrow$ & Mel L1 $\downarrow$ \\
    \midrule
    SpeckEVM \cite{shirakawa2025event} & $\checkmark$            & 0.267          & 0.620          & 1.130          & 0.5693 \\
    SpeckEVM \cite{shirakawa2025event} & & 0.241          & 0.613          & 1.179          & 0.7427 \\
    Event2Audio \cite{event2audio} & $\checkmark$                          & 0.266          & 0.668          & 1.250          & 0.5586 \\
    Event2Audio \cite{event2audio}  &            & 0.264          & 0.673          & 1.319          & 0.6511 \\
    \textbf{Ours} & $\checkmark$                                & \textbf{0.649} & \textbf{0.825} & \textbf{1.566} & \textbf{0.3190} \\
    \midrule
    \textit{Vocoder Ceiling} &           & 0.953          & 0.979          & 3.673          & -- \\
        \midrule
    \multicolumn{2}{l}{EvMic~\cite{yin2025evmic} (laser-matrix)}          & --             & 0.383          & --             & -- \\
    \bottomrule
  \end{tabular}
  }
\end{table}

\begin{figure}[t]
\centering
\includegraphics[width=0.8\linewidth]{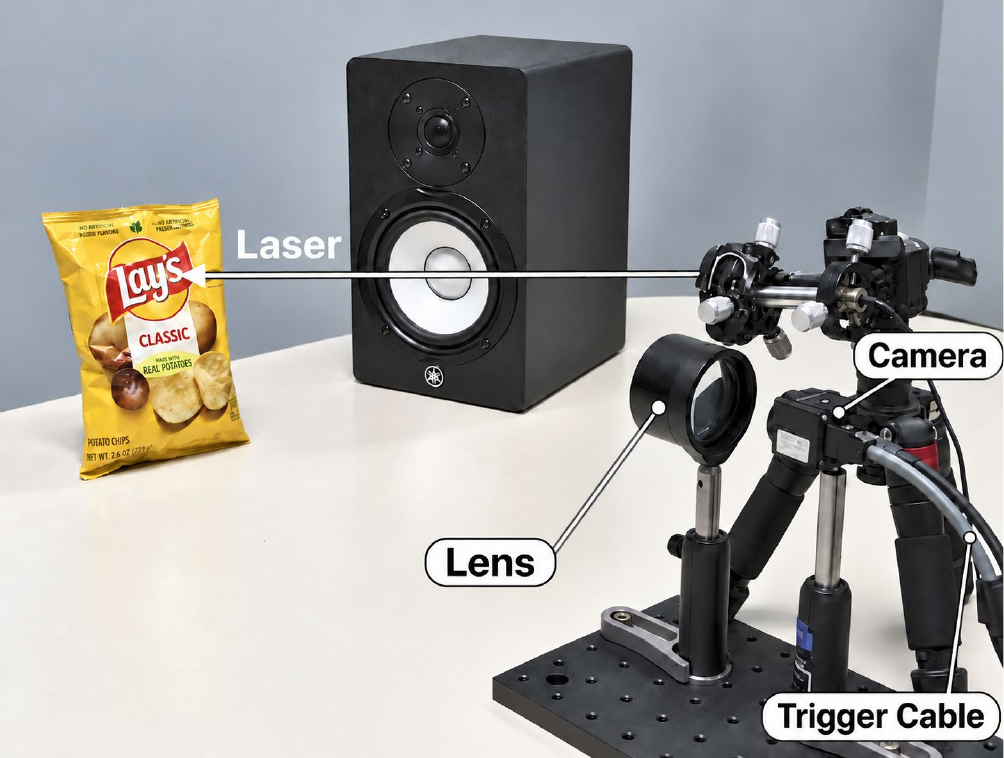}
\caption{\textbf{Data Collection Setup: }{We depict the physical setup of our data collection. A laser strikes a chip bag and it's speckle pattern is imaged by our event camera. For the distances used between objects, refer to \ref{sec:optical}.}}
\label{fig:real_setup}
\end{figure}

\section{Experiments and Results}
\label{sec:results}

\subsection{Optical Rig}
\label{sec:optical}
We replicate the system proposed by \cite{event2audio}, using a Prophesee EVK4 HD IMX636 event camera positioned behind an AC508-075-A-ML lens. We place a laser (Thorlabs CPS532) closely above the lens and attach a +2 diopter to focus the spot onto the chip bag. We place the chip bag 50 cm from the lens and diopter and the speaker 40 cm from the chip bag. The defocus distance (Figure~\ref{fig:defocus}) was set to 60 cm. We also set the camera biases to limit noise: on threshold: -16, low pass: 55, high-pass: 120, and refractory: 80.

\subsection{Training}
The 630 speakers are split into 8{,}635 / 494 / 1{,}787 three-second windows at a 1.5\,s hop.
Our 17.6\,M-parameter model is trained on four RTX A6000 GPUs. As mentioned in section \ref{sec:loss_weighting}, training runs in two stages differing only in the loss weights. Stage~1 was run for 7{,}800 steps at batch 24. The first 6{,}000 were run at the peak learning rate $3\times10^{-4}$, followed by 1{,}800 steps with learning rate $2\times10^{-4}$. Stage~2 initializes from Stage 1 and uses the final band weights for 4{,}500 steps at batch size 32 and learning rate $3\times10^{-4}$. We report the checkpoint with the lowest validation loss. 

\subsection{Comparison}
We use the publicly available Event2Audio implementation~\cite{event2audio}. Since code for Shirakawa et al.~\cite{shirakawa2025event} was unavailable, we approximate their method as closely as possible from the published description. We do not reproduce other methods because their implementations were not publicly available. The result reported by EvMic~\cite{yin2025evmic} is included only for context, as it uses a laser matrix setup and so is evaluated on its own recordings.
Both baselines \cite{shirakawa2025event,event2audio} are evaluated on the same 1{,}787 test windows from 168 unseen speakers, using the same log-mel definition and metric code. All vocoded results use the same HiFi-GAN \cite{hifi} vocoder, which improves the results of baseline methods.

Our method achieves the best results across all four metrics. Compared with Event2Audio through the same vocoder, ESTOI improves from 0.266 to 0.649, STOI from 0.668 to 0.825, and PESQ from 1.250 to 1.566. Mel L1 decreases from 0.5586 to 0.3190, a reduction of 42.9\%. Our method also outperforms both baselines when their native waveforms are evaluated. However, a substantial gap remains to audio synthesized from ground-truth mel spectrograms, which reaches STOI 0.979 and PESQ 3.673 with the same vocoder. 

\section{Conclusion}
We presented an event-based visual microphone trained on real recordings of laser-speckle motion from a vibrating chip bag. Our pipeline aligns events with reference audio at microsecond precision. A network built from standard convolutional and transformer components learns from these pairs and outperforms the evaluated classical baselines on unseen speakers. These results demonstrate that learning speech reconstruction directly from measured events is advantageous. 

\bibliographystyle{IEEEbib}
\bibliography{strings,refs}

\end{document}